\documentclass[10pt,twocolumn,letterpaper]{article}

\usepackage[pagenumbers]{cvpr}
\usepackage{microtype}
\usepackage{graphicx}
\usepackage{placeins}
\usepackage{multirow}
\usepackage{algorithm}
\usepackage{listings}
\definecolor{cvprblue}{rgb}{0.21,0.49,0.74}
\definecolor{ammcomment}{rgb}{0.25,0.50,0.35}
\definecolor{ammstring}{rgb}{0.70,0.33,0.10}
\definecolor{ammfunc}{rgb}{0.42,0.27,0.62}
\definecolor{ammbg}{rgb}{0.97,0.97,0.96}
\lstdefinestyle{ammcode}{
  language=Python,
  basicstyle=\ttfamily\footnotesize,
  keywordstyle=\bfseries\color{cvprblue},
  commentstyle=\color{ammcomment},
  stringstyle=\color{ammstring},
  emph={zeros,einsum,outer,solve,normalize,silu,sigmoid,rms_norm},
  emphstyle=\color{ammfunc},
  backgroundcolor=\color{ammbg},
  frame=none,
  xleftmargin=2pt,
  framexleftmargin=2pt,
  showstringspaces=false,
  keepspaces=true,
  columns=fullflexible,
  aboveskip=4pt,
  belowskip=4pt
}


\newcommand{\pubSOneGdnAll}{34.56}
\newcommand{\pubSOneMlpAll}{31.72}
\newcommand{\pubSOneTtrAll}{34.08}

\newcommand{\pubSOneWins}{26}

\newcommand{\pubSTwoGdnAll}{48.51}
\newcommand{\pubSTwoMlpAll}{48.29}
\newcommand{\pubSTwoTtrAll}{48.37}

\definecolor{cvprblue}{rgb}{0.21,0.49,0.74}
\usepackage[pagebackref,breaklinks,colorlinks,allcolors=cvprblue]{hyperref}
\def\confName{CVPR}
\def\confYear{2027}

\title{Associative Memory Mergers for Flexible Visual Token Compression}
\author{Ye Liu, Sihan Yang, Ruizhe Chen, Zihan Qiu, Bo Zheng,\\
  Xuejing Liu\textsuperscript{\textdagger}, Shuai Bai\textsuperscript{\textdagger}, Dayiheng Liu\\
  Alibaba Token Hub, Alibaba Group}

\AddToHook{shipout/foreground}{%
  \put(\dimexpr1in+\hoffset+\oddsidemargin\relax,-40bp){%
    \raisebox{0pt}[0pt][0pt]{\vbox{%
      \hbox to \textwidth{\normalfont\normalsize Preprint\hfil
        \includegraphics[width=18mm]{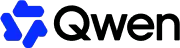}}%
      \vskip 3pt
      \hrule height 0.4pt
    }}%
  }%
}

\begin{document}
\raggedbottom
\maketitle
\begingroup
  \renewcommand{\thefootnote}{\textdagger}
  \footnotetext[0]{Corresponding authors.}
\endgroup

\begin{abstract}
Visual tokenization controls both the visual detail accessible to a multimodal large language model (MLLM) and its sequence cost.
Tasks demand different granularities, from coarse scene summaries to the fine local detail that small text and GUI grounding need. Yet concatenation-based connectors (Concat-MLP) fix the merging window through their projection width, and local pooling or single-query resamplers collapse each window into one vector.
We introduce Associative Memory Mergers (AMM), visual connectors that summarize each local window in a fixed-size multi-head associative memory of key--value pairs.
Shared per-feature projections and a normalized terminal-state readout decouple parameter shapes from window size, so one set of weights can switch spatial and temporal rates. The memory can be built by ridge regression (AMM-TTR) or by gated delta updates (AMM-GDN).
With frozen backbone blocks, AMM-GDN reaches Concat-MLP's final alignment loss in approximately $3.7$--$7\times$ fewer steps across three language backbones and raises the main model's mean over 30 public benchmark families from \pubSOneMlpAll{} to \pubSOneGdnAll{}.
After joint training, AMM matches Concat-MLP at the native $2\times2$ budget; with mixed-rate spatial training, one 29.9M-parameter AMM-GDN merger outperforms separately trained native-window Concat-MLP models and pooling or resampling baselines at $2\times2$, $3\times3$, and $4\times4$.
Exact state decomposition further shows that AMM-GDN allocates larger state-contribution shares to locally atypical patches.
\end{abstract}

\begin{figure*}[t]
  \centering
  \includegraphics[width=\textwidth]{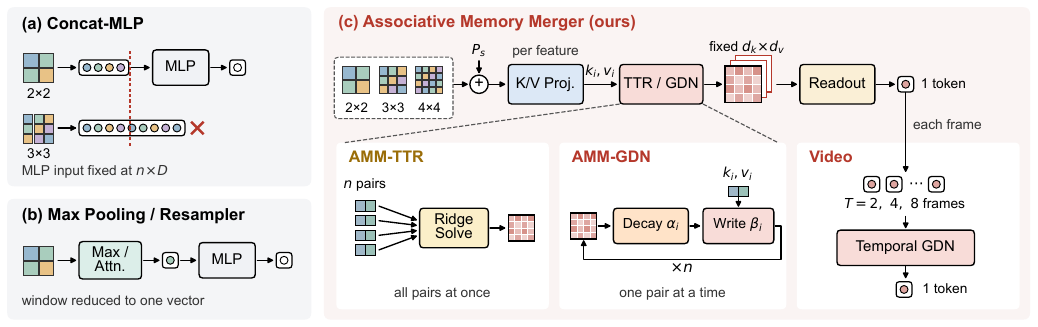}
  \caption{\textbf{Three local visual connectors.} \textbf{(a)} Concat-MLP concatenates the $n=s^2$ features of an $s\times s$ window, so the input width of its MLP fixes $n$. \textbf{(b)} Max pooling and single-query resampling reduce each window to one feature vector before an MLP. \textbf{(c)} AMM adds a resampled local positional table $P_s$, projects each feature to a key--value pair, constructs a fixed-size $d_k\times d_v$ memory per head, and maps the memories to one token with a shared normalized readout. AMM-TTR fits all pairs of a window jointly by ridge regression; AMM-GDN writes them one at a time with decay and write gates. For video, an independent temporal GDN merges the spatial outputs at the same location across $T$ frames. Varying $s$ and $T$ changes the token budget without changing the trained weights.}
  \label{fig:teaser}
\end{figure*}

\section{Introduction}
\label{sec:intro}

Visual tokenization decides what a multimodal large language model (MLLM) can see and what
seeing costs: the connector sets both the surviving detail and its token price. Documents, GUI
screenshots, and long videos contribute thousands of visual tokens~\cite{qwenteam2026qwen35,gemmateam2026gemma4,kimiteam2026kimik3}, yet tasks range from coarse scene summaries to the fine
cues that small text and GUI grounding need. Local connectors merge each $s\times s$ window of
encoder features into one token, so $s$ fixes one point on this rate--detail trade-off at design
time; we want an expressive fixed-budget summary whose rate switches at inference.

Existing connectors offer either an expressive summary or a switchable rate, not both, because each
property follows from how a window is represented before projection. Concat-MLP~\cite{bai2025qwen3vl,wang2025internvl35,qwenteam2026qwen35,kimiteam2026kimik3} concatenates the $n=s^2$ features and projects them, keeping position-specific
channels; its input width is $nD$, so each rate needs its own connector and training run, with
parameters growing quadratically in $n$ when hidden width scales with $n$. Pooling~\cite{cha2024honeybee,yao2024deco} and single-query
resamplers~\cite{hu2024mqt} reduce before projecting, so their shapes are window-agnostic, yet the
reduction returns one vector (channel-wise maxima or one attention-weighted average) that
cannot keep several distinct items together with their positions.

We change the representation: each window becomes a fixed-size, multi-slot memory of key--value
associations (\cref{fig:teaser}). Associative Memory Mergers (AMM) augment each feature with its
position in the window, project it to a key--value pair with shared weights, build a $d_k\times d_v$
memory per head, and read one token from the normalized terminal states. Content thus stays bound
to its position, and since no parameter shape depends on the window, one checkpoint switches rates
by regrouping features and resampling a local positional table. We compare joint
ridge regression (AMM-TTR)~\cite{christlein2019gmp,ttr2026rethinking} with sequential gated delta
updates (AMM-GDN)~\cite{yang2024deltanet,yang2025gated}; for video, a temporal GDN, applied either
after spatial merging or jointly with it, switches rates by varying the frame group size $T$.

With frozen backbone blocks, AMM-GDN reaches Concat-MLP's final alignment loss in approximately $7\times$
fewer steps on our main backbone and raises the 30-benchmark mean from \pubSOneMlpAll{} to \pubSOneGdnAll{}; on 1B and 1.7B
backbones, it lowers the final multimodal loss by approximately 8\%. An accumulation control (AMM-Bilinear) recovers only part
of the speedup, so the write rule matters. After full-model joint training, AMM-GDN matches Concat-MLP at the native $2\times2$ budget
(\pubSTwoGdnAll{} versus \pubSTwoMlpAll{}). After mixed-rate training, one 29.9M-parameter AMM-GDN checkpoint serves $2\times2$,
$3\times3$, and $4\times4$ spatial windows without retraining, outperforming separately trained native-window
Concat-MLP models (up to 377.5M parameters) at all three spatial rates; temporal GDN variants likewise switch across $T=2,4,8$ with fixed weights. Exact state decomposition shows that
the write gates of AMM-GDN favor locally atypical patches.

Our main contributions are threefold:
\begin{itemize}
  \item \textbf{Architecture:} We propose AMM, a local connector family that compresses each window into a fixed-size associative memory via ridge regression or gated delta updates.
  \item \textbf{Dynamic compression:} AMM switches spatial and temporal rates at inference; a single mixed-rate AMM-GDN outperforms pooling, resampling, and separately trained Concat-MLP models at $2\times2$, $3\times3$, and $4\times4$.
  \item \textbf{Training efficiency and interpretability:} AMM accelerates vision--language alignment and allocates larger state shares to locally atypical encoder features.
\end{itemize}

\section{Related Work}
\label{sec:related}

\paragraph{Visual token compression.}
Dynamic resolution tiling~\cite{bai2025qwen3vl,wang2025internvl35} and multi-scale pooling~\cite{gemmateam2026gemma4} control visual token budgets. Connector choices include fixed-window pixel-unshuffle MLPs~\cite{bai2025qwen3vl,wang2025internvl35,qwenteam2026qwen35,kimiteam2026kimik3}, pooling and locality-enhanced convolutions~\cite{cha2024honeybee,yao2024deco}, two-stage discrete compression~\cite{openbmb2026minicpmv47}, and variable-length query resampling~\cite{hu2024mqt}. AMM instead keeps a matrix-valued key--value memory per window: unlike fixed-window MLPs, its parameter shapes are independent of window size, and unlike pooling or single-query resampling, it retains several position-bound items per window.

\paragraph{Regression and delta memories.}
Generalized Max Pooling~\cite{christlein2019gmp} fits local descriptors to a constant target by ridge regression; TTR-Compressor~\cite{ttr2026rethinking} derives regression targets from input tokens and uses the fitted weights as compressed representations. DeltaNet~\cite{yang2024deltanet} and Gated DeltaNet~\cite{yang2025gated} maintain matrix states via delta updates and, for the latter, learned decay. AMM adapts these construction rules to local visual merging and projects the terminal state into a token, whereas sequence-level delta layers query the state at each step.

\section{Method}
\label{sec:method}

An \textbf{Associative Memory Merger (AMM)} constructs matrix memories from a local window's key--value features, then projects the terminal states to one language-model token (\cref{fig:teaser}c). The three variants, AMM-Bilinear, AMM-TTR, and AMM-GDN, share the projection and readout architecture and differ only in the memory construction rule. Because no parameter shape depends on the window size, one checkpoint can switch spatial and temporal compression rates (\cref{sec:method_flex,sec:method_temporal}). Algorithm~\ref{alg:amm} gives the pseudocode.

\paragraph{Notation.}
An $s\times s$ spatial window contains $n=s^2$ features $x_1,\ldots,x_n\in\mathbb{R}^{D}$ in raster order. The output is one token $z\in\mathbb{R}^{D_o}$, where $D_o$ is the language-model width. AMM uses $H$ heads with key dimension $d_k$ and value dimension $d_v$. For each head, $K\in\mathbb{R}^{n\times d_k}$ and $V\in\mathbb{R}^{n\times d_v}$ stack the keys and values as rows, and $S\in\mathbb{R}^{d_k\times d_v}$ is the memory. We omit the head index $h$ when a statement holds for every head and omit bias terms and normalization gains from the equations for clarity. For comparison, Concat-MLP computes
\begin{equation}
  z_{\mathrm{MLP}} = W_2\,\operatorname{GELU}\bigl(W_1[x_1;\ldots;x_n]\bigr),
  \label{eq:mlp_merger}
\end{equation}
where $[\,\cdot\,;\cdot\,]$ denotes concatenation and $W_2\in\mathbb{R}^{D_o\times D_{\mathrm{hid}}}$. Its first layer $W_1\in\mathbb{R}^{D_{\mathrm{hid}}\times nD}$ gives each window position a separate block of columns, so its shape fixes $n$.

\subsection{Associative Memory Merging}
\label{sec:method_unified}

\paragraph{Keys and values.}
A local positional table $P_s\in\mathbb{R}^{s^2\times D}$, resampled from a learned base grid, supplies an entry $p_i$ for each spatial position. Each head projects $u_i=x_i+p_i$ into a key and a value,
\begin{equation}
  \begin{aligned}
    k_i^{(h)} &= \operatorname{L2Norm}\bigl(W_K^{(h)}u_i\bigr),\\
    v_i^{(h)} &= \operatorname{SiLU}\bigl(W_V^{(h)}u_i\bigr),
  \end{aligned}
  \label{eq:kv_proj}
\end{equation}
where $\operatorname{L2Norm}$ rescales a vector to unit Euclidean length, $W_K^{(h)}\in\mathbb{R}^{d_k\times D}$, and $W_V^{(h)}\in\mathbb{R}^{d_v\times D}$. Unit-norm keys make the Gram matrix $G=KK^\top$ in AMM-TTR a matrix of pairwise cosine similarities with unit diagonal.

\paragraph{Memory.}
Each head summarizes its pairs in a memory $S$, a linear map intended to retrieve values from keys, $S^\top k_i\approx v_i$. Each window has a separate memory with $d_k d_v$ entries regardless of $n$. The learned parameters are shared across windows and remain fixed during the forward pass.

\paragraph{Readout.}
All variants read one token from the normalized terminal states,
\begin{align}
  \overline{S}^{(h)} &= \operatorname{RMSNorm}\bigl(S^{(h)}\bigr), \label{eq:state_rms}\\
  z &= W_o\bigl[\operatorname{vec}\overline{S}^{(1)};\ldots;\operatorname{vec}\overline{S}^{(H)}\bigr], \label{eq:readout}
\end{align}
where $\operatorname{RMSNorm}$ normalizes each memory by the root mean square of its entries and $W_o\in\mathbb{R}^{D_o\times H d_k d_v}$. Normalization keeps the readout inputs on a comparable scale across construction rules and window sizes.

\subsection{Memory Construction Rules}
\label{sec:method_rules}

AMM-Bilinear accumulates the window's pairs, AMM-TTR fits them jointly, and AMM-GDN writes them sequentially with learned forgetting.

\paragraph{AMM-Bilinear: accumulation.}\label{sec:method_bilinear}
AMM-Bilinear averages the key--value outer products,
\begin{equation}
  S_{\mathrm{bil}}=\frac{1}{n}K^\top V=\frac{1}{n}\sum_{i=1}^{n}k_i v_i^\top.
  \label{eq:bilinear_state}
\end{equation}
Each pair is added independently, so correlated keys can interfere during retrieval. AMM-Bilinear is an accumulation control: its state equals one unit gradient step from $S=0$ on the objective in \cref{eq:ridge_obj}, but it does not in general minimize that objective (\cref{sec:app_mechanism}).

\paragraph{AMM-TTR: ridge regression.}\label{sec:method_ttr}
Following test-time regression~\cite{ttr2026rethinking}, AMM-TTR jointly fits the pairs by ridge regression with regularization strength $\lambda>0$,
\begin{equation}
  \mathcal{L}(S)=\frac{1}{2n}\bigl\|KS-V\bigr\|_F^2+\frac{\lambda}{2}\|S\|_F^2,
  \label{eq:ridge_obj}
\end{equation}
whose stationarity condition $\nabla_S\mathcal{L}=0$ yields the dual solution (\cref{sec:app_mechanism}),
\begin{equation}
  S_{\mathrm{ttr}}=K^\top\bigl(G+n\lambda I_n\bigr)^{-1}V,\qquad G=KK^\top.
  \label{eq:ttr_state}
\end{equation}
The Gram matrix $G$ accounts for correlations among keys. Computing $S_{\mathrm{ttr}}$ requires one $n\times n$ linear solve per head and window.

\paragraph{AMM-GDN: gated delta updates.}\label{sec:method_gdn}
AMM-GDN builds the memory with gated delta updates~\cite{yang2024deltanet,yang2025gated}. Each head $h$ computes a decay gate and a write gate from the position-augmented input,
\begin{equation}
  \bigl(\alpha_i^{(h)},\,\beta_i^{(h)}\bigr)=\sigma\bigl(W_g^{(h)}u_i\bigr)\in(0,1)^2,
  \label{eq:gates}
\end{equation}
where $\sigma$ is the logistic sigmoid and $W_g^{(h)}\in\mathbb{R}^{2\times D}$. Starting from $S_0=0$ in every window, each head processes the pairs in scan order,
\begin{align}
  \widetilde{S}_i &= \alpha_i S_{i-1}, \label{eq:gdn_decay}\\
  e_i &= v_i-\widetilde{S}_i^\top k_i, \label{eq:gdn_residual}\\
  S_i &= \widetilde{S}_i+\beta_i k_i e_i^\top, \qquad i=1,\ldots,n, \label{eq:gdn_write}
\end{align}
and returns $S_{\mathrm{gdn}}=S_n$. Each residual write is a gradient step on the current pair's squared retrieval error (\cref{sec:app_mechanism}); $\alpha_i$ controls retention and $\beta_i$ the step size. AMM-GDN requires $n$ sequential rank-one updates per window and no linear solve; \cref{sec:app_cost} quantifies the cost.

\begin{table*}[t]
\centering\small
\setlength{\tabcolsep}{3.2pt}
\caption{\textbf{Stage~1 domain performance at native $2\times2$ compression.} Parenthesized counts give the number of benchmark families in each mean; six additional perception and knowledge families are included in All~(30) (\cref{tab:full_s1}). Bold and underline mark the best and second-best scores.}
\label{tab:s1_main}
\begin{tabular*}{\textwidth}{@{\extracolsep{\fill}}lccccccc@{}}
\toprule
    Merger & Params & All (30) & GUI (3) & OCR (4) & Grounding (3) & General (4) & Video (10) \\
\midrule
Concat-MLP & 30.7M & 31.72 & 4.67 & 31.40 & 19.48 & 43.03 & 41.10 \\
Max Pooling & 30.7M & 32.85 & 5.48 & 34.32 & 21.52 & \underline{44.49} & 41.08 \\
Single-Query Resampler & 30.7M & 32.56 & 4.59 & 33.32 & 19.51 & \textbf{44.70} & 41.29 \\
\midrule
AMM-TTR & 29.9M & \underline{34.08} & \underline{9.05} & \textbf{37.77} & \underline{22.57} & 43.73 & \underline{42.57} \\
AMM-GDN & 29.9M & \textbf{34.56} & \textbf{10.50} & \underline{37.06} & \textbf{25.11} & 43.92 & \textbf{43.49} \\
\bottomrule
\end{tabular*}

\end{table*}

\subsection{Spatial Rate Switching}
\label{sec:method_flex}

Changing $s$ leaves all weight shapes fixed: $W_K^{(h)}$, $W_V^{(h)}$, and $W_g^{(h)}$ act on individual features, while $W_o$ acts on fixed-size memories. We learn a base positional grid $P_{s_0}$ of size $s_0\times s_0$ ($s_0=2$ in our experiments) and obtain $P_s$ by bilinear interpolation to $s\times s$. Thus a checkpoint trained at $2\times2$ can use $3\times3$ or $4\times4$ windows by regrouping features and resampling the same grid, without retraining. Mixed-rate training uses the same parameters across sampled window sizes (\cref{sec:exp_flex}).

\subsection{Temporal Extension}
\label{sec:method_temporal}

For the temporal experiments, we remove the default pipeline's pre-ViT 3D patch-embedding convolution and use per-frame patch embeddings with a 3D ViT~\cite{kimiteam2026kimik3}, which isolates the effect of the temporal merger. Spatial AMM-GDN merges each frame, then an independent temporal GDN combines outputs at the same spatial location across $T$ consecutive frames,
\begin{equation}
\begin{aligned}
  y_{\tau,p} &= \operatorname{AMM}_{s}\!\left((x_{\tau,i})_{i\in \Omega_p}\right),\\
  z_{g,p} &= \operatorname{AMM}_{t}\!\left((y_{\tau,p})_{\tau\in g}\right).
\end{aligned}
\label{eq:factorized_temporal}
\end{equation}
Here $\Omega_p$ lists the spatial indices of window $p$ in raster order and $g$ lists $T$ consecutive frames in chronological order; $T$ is the temporal compression factor. The temporal module has its own projections, gated delta updates, and normalized readout, and resets its state for each group. The write order carries temporal information, so we do not add temporal embeddings. Images bypass the temporal module. We call this the separate design.

Changing $T$ regroups the spatial outputs while preserving both modules' weights and the ViT's temporal attention window. As an alternative, a joint spatiotemporal design builds one AMM-GDN memory from each tube of $Ts^2$ encoder features, scanning consecutive frames at each spatial position; all frames share $P_s$, with no temporal positional table. \Cref{sec:exp_temporal} compares the two designs at $T=2,4,8$.

\begin{figure*}[t]
\centering
\includegraphics[width=\textwidth]{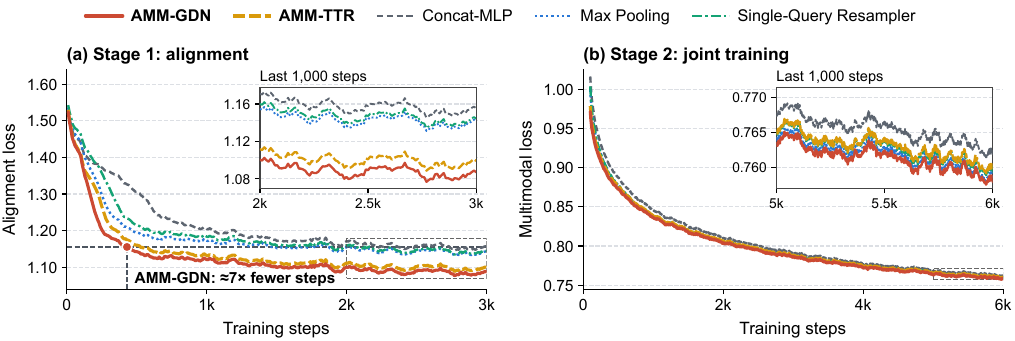}
\caption{\textbf{Training dynamics at native $2\times2$ compression.} \textbf{(a)} Stage~1 alignment loss for five mergers (AMM-Bilinear is compared in \cref{sec:exp_ablation}). The dashed line marks Concat-MLP's final smoothed loss. \textbf{(b)} Stage~2 multimodal loss for five mergers; insets enlarge the final 1,000 steps with the same smoothing.}
\label{fig:training_loss}
\end{figure*}

\section{Experiments}
\label{sec:experiments}

We compare mergers at the native $2\times2$ rate after alignment and joint training (\cref{sec:exp_s1,sec:exp_s2}), switch spatial and temporal rates with fixed weights (\cref{sec:exp_flex,sec:exp_temporal}), and then ablate and analyze the design (\cref{sec:exp_ablation,sec:exp_allocation}).

\subsection{Experimental Setup}
\label{sec:exp_setup}

\paragraph{Models and training.}
We pair a SoViT-400m vision encoder ($D=1152$, $16\times16$ patches) with a self-trained Qwen3.5-25B-A3B language backbone ($D_o=2048$)~\cite{qwenteam2026qwen35}. Stage~1 trains the merger, its $2\times2$ local positional table, and the vision encoder's $48\times48$ learned positional embeddings (bilinearly interpolated to dynamic input resolutions) on 100B vision--language (VL) tokens, with all language-backbone and ViT transformer blocks frozen. Stage~2 continues from Stage~1 and trains the full model on 100B text tokens and 100B VL tokens. The VL data include single-image, multi-image, document/OCR, GUI, and video examples. For video, the default pipeline applies a 3D patch-embedding convolution before the ViT, which halves the frame count; the mergers then operate per frame. Both stages use AdamW, sequence length 32,768, and a global batch size of 1,024. The learning rate decays from $10^{-4}$ to $3\times10^{-5}$ with a cosine schedule in Stage~1 and from $3\times10^{-5}$ to $10^{-5}$ in Stage~2. Unless stated otherwise, we evaluate at the end of each stage.

\paragraph{Baselines.}
Concat-MLP uses pixel unshuffle and a two-layer GELU MLP. Max Pooling, which takes channel-wise maxima within each window before an MLP, and Single-Query Resampler~\cite{cha2024honeybee,yao2024deco,hu2024mqt} provide window-size-agnostic alternatives; compact labels abbreviate the latter as Resampler. These three mergers have 30.7M parameters each. The three AMMs share the projection, positional-table, and readout architecture, with $H=16$, $d_k=72$, $d_v=12$, and 29.9M parameters. AMM-TTR extends TTR-Compressor~\cite{ttr2026rethinking} with this multi-head construction, matched to the parameter budget of the other mergers, and uses $\lambda=0.01$. Native-$2\times2$ mergers share the data recipe and schedule; we perform no merger-specific hyperparameter search.

\begin{table}[t]
\centering\footnotesize
\setlength{\tabcolsep}{3pt}
\caption{\textbf{Stage~2 performance at native $2\times2$ compression.} All, Image, Video, GUI, and OCR average 30, 20, 10, 3, and 4 families; bold and underline mark the best and second-best scores.}
\label{tab:s2_main}
\begin{tabular*}{\linewidth}{@{\extracolsep{\fill}}lccccc@{}}
\toprule
    Merger & All & Image & Video & GUI & OCR \\
\midrule
Concat-MLP & 48.29 & 46.04 & \underline{52.81} & 39.30 & 58.52 \\
Max Pooling & 48.29 & 45.84 & \textbf{53.18} & 40.49 & 56.55 \\
Single-Query Resampler & 48.18 & 46.10 & 52.34 & \underline{40.91} & \underline{58.80} \\
\midrule
AMM-TTR & \underline{48.37} & \underline{46.43} & 52.25 & 40.53 & 57.90 \\
AMM-GDN & \textbf{48.51} & \textbf{46.61} & 52.30 & \textbf{41.87} & \textbf{59.27} \\
\bottomrule
\end{tabular*}

\end{table}

\paragraph{Compression rates.}
Spatial mergers train at $2\times2$ unless stated otherwise. For AMM-TTR, AMM-GDN, Max Pooling, and Single-Query Resampler, mixed-rate training samples $2\times2$, $3\times3$, and $4\times4$ windows in a $5{:}3{:}2$ ratio during the final approximately 35B Stage~2 tokens, of which approximately 17.5B are VL tokens. Inference-time rate switching changes the window size and resamples the positional table without retraining.

\paragraph{Evaluation.}
We report the mean over 30 public benchmark families: 20 image and 10 video. Each family contributes one score on a 0--100 scale after averaging its conditions. Both stages and all spatial rates use this set; temporal experiments use its 10-video subset. Evaluation metrics and aggregation rules are given in \cref{sec:app_public}.

\subsection{Alignment with Frozen Backbone Blocks}
\label{sec:exp_s1}

\paragraph{Alignment steps.}
AMM-GDN reaches and sustains Concat-MLP's final smoothed alignment loss in 430 steps rather than 3,000, approximately $7\times$ fewer (\cref{fig:training_loss}a; protocol in \cref{sec:app_full_public}). AMM-TTR reaches the same target in 530 steps, compared with 2,060 for Max Pooling and 2,330 for Single-Query Resampler.

\paragraph{Downstream performance.}
AMM-GDN improves over Concat-MLP on \pubSOneWins{} of 30 benchmark families, raising the mean from \pubSOneMlpAll{} to \pubSOneGdnAll{} (\cref{tab:s1_main}). On GUI grounding, AMM-GDN gains 5.83 points over Concat-MLP. No merger leads every domain: AMM-TTR has the highest OCR/chart mean, whereas Single-Query Resampler leads general tasks. Single-Query Resampler's lead on general tasks comes from MMMU-Pro, MMBench, and VisualPuzzles, while AMM-GDN scores higher on MMStar. Per-benchmark scores are in \cref{sec:app_full_public}.

\begin{table}[t]
\centering\footnotesize
\setlength{\tabcolsep}{3pt}
\caption{\textbf{Spatial compression after joint training.} Group labels give the training windows; each row reports the 30-benchmark mean with fixed weights. Bold and underline mark the best and second-best scores in each of the first two groups.}
\label{tab:s2_spatial}
\begin{tabular*}{\linewidth}{@{\extracolsep{\fill}}lrrrr@{}}
\toprule
 & & \multicolumn{3}{c}{Inference window} \\
\cmidrule(lr){3-5}
Merger & Params (M) & $2\times2$ & $3\times3$ & $4\times4$ \\
\midrule
\multicolumn{5}{l}{\textit{Trained at $2\times2$ only}} \\
Max Pooling & 30.7 & 48.29 & 44.40 & 39.37 \\
Single-Query Resampler & 30.7 & 48.18 & 44.73 & 40.50 \\
AMM-TTR & 29.9 & \underline{48.37} & \textbf{45.17} & \textbf{41.16} \\
AMM-GDN & 29.9 & \textbf{48.51} & \underline{45.08} & \underline{40.56} \\
\midrule
\multicolumn{5}{l}{\textit{Mixed-rate training at $2\times2$, $3\times3$, $4\times4$}} \\
Max Pooling & 30.7 & \underline{48.64} & 46.22 & 43.76 \\
Single-Query Resampler & 30.7 & 48.08 & 45.96 & 43.71 \\
AMM-TTR & 29.9 & 48.52 & \underline{46.47} & \underline{43.97} \\
AMM-GDN & 29.9 & \textbf{48.78} & \textbf{46.54} & \textbf{44.39} \\
\midrule
\multicolumn{5}{l}{\textit{Separately trained native-window references}} \\
Concat-MLP ($2\times2$) & 30.7 & 48.29 & --- & --- \\
Concat-MLP ($3\times3$) & 128.7 & --- & 45.60 & --- \\
Concat-MLP ($4\times4$) & 377.5 & --- & --- & 44.22 \\
\bottomrule
\end{tabular*}

\end{table}

\begin{figure*}[t]
\centering
\includegraphics[width=\textwidth]{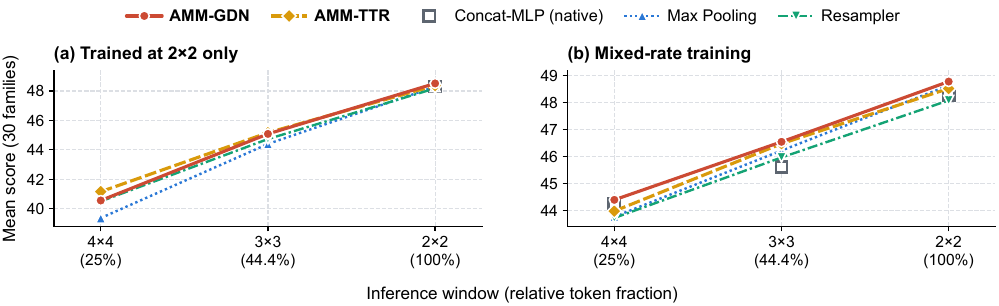}
\caption{\textbf{Spatial rate switching after Stage~2.} Mean over 30 benchmark families after \textbf{(a)} training at $2\times2$ only and \textbf{(b)} mixed-rate training. Each curve reuses one checkpoint across inference rates; Concat-MLP squares are separately trained native-window models. Inference windows are evenly spaced. Panels use different y-axis ranges.}
\label{fig:pareto}
\end{figure*}

\begin{table*}[t]
\centering\footnotesize
\setlength{\tabcolsep}{2pt}
\renewcommand{\arraystretch}{0.94}
\caption{\textbf{Spatial rate switching after mixed-rate joint training.} Each model keeps its weights fixed across inference windows. Subcolumns indicate inference windows. Bold and underline mark the best and second-best scores at each inference rate.}
\label{tab:full_spatial_mixed}
\begin{tabular*}{\textwidth}{@{\extracolsep{\fill}}lrrrrrrrrrrrr@{}}
\toprule
 & \multicolumn{3}{c}{Max Pooling} & \multicolumn{3}{c}{Resampler} & \multicolumn{3}{c}{AMM-TTR} & \multicolumn{3}{c}{AMM-GDN} \\
\cmidrule(lr){2-4}\cmidrule(lr){5-7}\cmidrule(lr){8-10}\cmidrule(lr){11-13}
Benchmark & $2\times2$ & $3\times3$ & $4\times4$ & $2\times2$ & $3\times3$ & $4\times4$ & $2\times2$ & $3\times3$ & $4\times4$ & $2\times2$ & $3\times3$ & $4\times4$ \\
\midrule
MMMU-Pro~\cite{bench_MMMUPro} & \textbf{42.72} & \textbf{41.30} & \underline{39.54} & 40.69 & \underline{40.38} & \textbf{40.26} & 39.97 & 39.86 & 37.46 & \underline{40.92} & 40.00 & 38.15 \\
MMStar~\cite{bench_MMStar} & \underline{62.20} & \underline{61.00} & \textbf{59.53} & 61.93 & 60.47 & 58.47 & \textbf{62.73} & \textbf{61.47} & 58.53 & 60.40 & 60.27 & \underline{59.27} \\
MMBench v1.1~\cite{bench_MMBench} & 78.09 & 77.41 & 76.76 & 77.68 & 76.90 & 76.26 & \textbf{79.19} & \underline{78.36} & \underline{76.86} & \underline{78.55} & \textbf{78.87} & \textbf{77.91} \\
VisualPuzzles~\cite{bench_VisualPuzzles} & \textbf{36.82} & \underline{36.47} & \underline{35.19} & 36.30 & 34.50 & \underline{35.19} & 36.13 & \textbf{36.56} & \textbf{35.53} & \underline{36.64} & 35.96 & 33.39 \\
\addlinespace[2pt]
RealWorldQA~\cite{bench_RealWorldQA} & \underline{70.35} & \underline{70.21} & \underline{69.93} & 69.50 & 69.50 & 68.09 & 70.07 & 69.65 & 69.36 & \textbf{70.50} & \textbf{70.92} & \textbf{70.50} \\
BLINK~\cite{bench_BLINK} & \textbf{57.35} & \textbf{57.06} & \underline{55.54} & 56.33 & 54.51 & 54.80 & 57.04 & 56.18 & 54.77 & \underline{57.29} & \underline{56.76} & \textbf{56.55} \\
VisFactor~\cite{bench_VisFactor} & \underline{15.36} & \underline{15.20} & \underline{15.59} & 14.19 & 14.40 & 13.14 & 15.26 & 14.21 & 14.03 & \textbf{16.29} & \textbf{15.56} & \textbf{16.80} \\
BabyVision~\cite{bench_BabyVision} & \textbf{20.10} & \underline{13.66} & \underline{15.72} & \underline{14.69} & 12.63 & 13.40 & 14.18 & \textbf{15.72} & 15.46 & 13.92 & \underline{13.66} & \textbf{16.75} \\
\addlinespace[2pt]
SimpleVQA~\cite{bench_SimpleVQA} & 46.86 & \textbf{46.86} & \textbf{46.02} & \underline{47.06} & 46.52 & \underline{45.58} & 46.81 & 45.63 & 44.54 & \textbf{47.90} & \underline{46.72} & 45.19 \\
WorldVQA~\cite{bench_WorldVQA} & 15.60 & \underline{15.80} & \textbf{14.87} & 15.03 & 15.37 & 13.70 & \textbf{16.53} & 15.60 & 14.17 & \underline{15.73} & \textbf{15.90} & \underline{14.20} \\
\addlinespace[2pt]
CharXiv (reasoning)~\cite{bench_CharXiv} & 40.80 & 37.80 & 34.60 & 42.40 & \underline{39.30} & 36.80 & \underline{43.10} & \textbf{40.60} & \underline{37.40} & \textbf{43.60} & \textbf{40.60} & \textbf{39.30} \\
OCRBench~\cite{bench_OCRBench} & \textbf{81.30} & 78.30 & 73.50 & 80.60 & \underline{78.80} & \underline{74.10} & 79.90 & 77.80 & 72.70 & \underline{80.80} & \textbf{79.30} & \textbf{75.80} \\
OCRBench v2~\cite{bench_OCRBench_v2} & 54.28 & 50.41 & \underline{45.14} & \underline{54.60} & \underline{50.44} & 45.04 & 54.23 & 50.37 & 44.85 & \textbf{55.33} & \textbf{51.41} & \textbf{46.69} \\
UNIKIE-BENCH~\cite{bench_UNIKIE} & 49.15 & 47.38 & 41.34 & \underline{55.96} & \textbf{52.49} & \textbf{46.78} & 53.77 & 50.82 & 44.56 & \textbf{56.18} & \underline{52.33} & \underline{46.14} \\
\addlinespace[2pt]
ODinW-13~\cite{bench_ODinW13} & 38.10 & \underline{37.58} & \textbf{36.42} & \textbf{40.98} & \textbf{37.87} & \underline{35.02} & \underline{40.69} & 36.04 & 34.86 & 39.62 & 34.95 & 32.54 \\
COCO (Rex-Omni)~\cite{bench_COCO,bench_RexOmni} & 45.84 & 42.72 & 38.08 & \underline{46.52} & \underline{43.98} & \underline{39.53} & \textbf{47.75} & \textbf{45.48} & \textbf{40.78} & 44.65 & 42.78 & 38.09 \\
Ref-Adv-s~\cite{bench_RefAdv} & \underline{48.42} & \textbf{45.10} & \textbf{40.37} & 44.31 & 40.37 & \underline{35.46} & 47.81 & \textbf{45.10} & \textbf{40.37} & \textbf{49.04} & \underline{44.66} & \textbf{40.37} \\
\addlinespace[2pt]
ScreenSpot-Pro~\cite{bench_ScreenSpotPro} & 44.28 & 36.37 & 26.00 & 43.14 & 36.18 & 26.63 & \underline{46.05} & \underline{38.01} & \textbf{30.30} & \textbf{47.82} & \textbf{39.03} & \underline{29.48} \\
UI-Vision~\cite{bench_UIVision} & 25.30 & 20.99 & 15.62 & 25.46 & 19.62 & 16.30 & \underline{27.10} & \underline{21.48} & \underline{17.50} & \textbf{28.02} & \textbf{22.18} & \textbf{18.31} \\
OSWorld-G~\cite{bench_OSWorldG} & \underline{54.12} & 40.98 & 29.80 & 52.55 & \underline{42.75} & 33.53 & \textbf{54.51} & \textbf{43.53} & \textbf{39.61} & \underline{54.12} & \textbf{43.53} & \underline{35.69} \\
\midrule
Video-MMMU~\cite{bench_VideoMMMU} & \textbf{59.11} & 55.00 & 52.33 & \textbf{59.11} & \underline{55.11} & \textbf{54.67} & \underline{57.67} & \textbf{55.33} & 52.89 & 57.11 & 54.56 & \underline{53.44} \\
MMVU (val)~\cite{bench_MMVU} & \textbf{60.80} & \underline{60.10} & \textbf{59.80} & 59.70 & 59.60 & 58.60 & 58.80 & \underline{60.10} & 57.90 & \underline{60.20} & \textbf{60.50} & \underline{59.10} \\
Video SimpleQA~\cite{bench_VideoSimpleQA} & \textbf{40.16} & \underline{39.16} & \underline{39.23} & 39.09 & \textbf{40.23} & \textbf{39.69} & 39.16 & 38.16 & 38.09 & \underline{39.76} & 38.43 & 37.29 \\
MME-VideoOCR~\cite{bench_VideoOCR} & \textbf{64.40} & \underline{61.95} & \underline{59.75} & 63.20 & 61.40 & 59.60 & \underline{63.25} & 61.70 & 59.00 & \textbf{64.40} & \textbf{62.85} & \textbf{60.70} \\
LVBench~\cite{bench_LVBench} & \underline{51.84} & \underline{48.61} & 47.13 & 51.19 & \textbf{49.13} & \textbf{47.58} & 50.87 & 47.58 & 45.84 & \textbf{52.16} & 48.35 & \underline{47.45} \\
MLVU (MCQ)~\cite{bench_MLVU} & \underline{72.63} & 71.21 & \underline{70.06} & \textbf{72.86} & \underline{71.30} & 69.41 & 72.45 & 71.16 & 69.41 & 71.90 & \textbf{71.48} & \textbf{70.19} \\
Video-MME-v2 (Avg Acc)~\cite{bench_VideoMMEv2} & 29.98 & 28.91 & 27.80 & 29.23 & 28.47 & 28.27 & \textbf{30.69} & \underline{29.61} & \underline{28.83} & \underline{30.45} & \textbf{29.69} & \textbf{28.91} \\
MVBench~\cite{bench_MVBench} & \textbf{63.70} & \underline{63.04} & \underline{61.92} & \underline{63.57} & \textbf{63.09} & \textbf{62.54} & 63.02 & 62.44 & 61.49 & 63.37 & 62.14 & 61.12 \\
TVBench~\cite{bench_TVBench} & \underline{57.98} & 55.68 & \textbf{55.64} & 56.32 & \underline{56.04} & 54.61 & \textbf{58.57} & \textbf{57.07} & 53.74 & 56.48 & 54.93 & \underline{54.65} \\
TOMATO~\cite{bench_TOMATO} & \textbf{31.47} & \textbf{30.32} & \textbf{29.51} & 28.23 & 27.49 & \underline{28.37} & 28.44 & \underline{28.57} & 28.17 & \underline{30.32} & 27.96 & 27.63 \\
\midrule
All (30) & \underline{48.64} & 46.22 & 43.76 & 48.08 & 45.96 & 43.71 & 48.52 & \underline{46.47} & \underline{43.97} & \textbf{48.78} & \textbf{46.54} & \textbf{44.39} \\
\bottomrule
\end{tabular*}

\end{table*}

\subsection{Performance after Joint Training}
\label{sec:exp_s2}

Joint training narrows the Stage~1 gap: AMM-GDN scores \pubSTwoGdnAll{}, Concat-MLP \pubSTwoMlpAll{}, and AMM-TTR \pubSTwoTtrAll{} (\cref{tab:s2_main}). Stage~2 losses nearly coincide: their final-1,000-step multimodal means range from 0.761 (AMM-GDN) to 0.765 (Concat-MLP; \cref{fig:training_loss}b). Under the default video pipeline with the pre-ViT 3D convolution, AMM-GDN improves over Concat-MLP on GUI grounding (41.87 versus 39.30) and OCR (59.27 versus 58.52) but scores lower on video (52.30 versus 52.81). \Cref{sec:exp_temporal} evaluates dedicated temporal AMM-GDN designs without this 3D convolution.

\subsection{Spatial Compression at Multiple Rates}
\label{sec:exp_flex}

\paragraph{Unseen rates.}
Relative to the native $2\times2$ window at a fixed input patch grid, $3\times3$ and $4\times4$ windows keep 44.4\% and 25\% of the tokens. At $4\times4$, AMM-TTR has the smallest mean drop among models trained only at $2\times2$: 7.21 points, versus 7.95 for AMM-GDN, 7.68 for Single-Query Resampler, and 8.92 for Max Pooling (\cref{tab:s2_spatial}; \cref{fig:pareto}a). AMM-TTR and AMM-GDN retain the highest absolute scores, 41.16 and 40.56, compared with 40.50 and 39.37 for the resampling and pooling baselines.

\paragraph{Mixed-rate training.}
Mixed-rate training reduces the cost of stronger compression (\cref{fig:pareto}b). At $4\times4$, AMM-TTR improves from 41.16 to 43.97, AMM-GDN from 40.56 to 44.39, Max Pooling from 39.37 to 43.76, and Single-Query Resampler from 40.50 to 43.71. Mixed-rate AMM-GDN has the highest mean of the four mergers at every inference rate (48.78, 46.54, and 44.39; \cref{tab:s2_spatial}) and, ties included, is best on 14 of 30 families at $3\times3$ and 13 at $4\times4$ (\cref{tab:full_spatial_mixed}). The cost of compression falls mainly on image tasks: for all four mergers, moving from $2\times2$ to $4\times4$ costs 5.3--5.9 points on the image mean but only 1.9--2.9 on the video mean.

\paragraph{Native-window references.}
Separately trained Concat-MLPs use their native window in both stages and at inference. With hidden width $s^2D$, their MLPs have $s^4D^2+s^2DD_o$ weights: 30.7M, 128.7M, and 377.5M at $2\times2$, $3\times3$, and $4\times4$, so the larger references are not parameter-matched to AMM-GDN. Native-$3\times3$ and native-$4\times4$ Concat-MLPs score 45.60 and 44.22, versus 46.54 and 44.39 for mixed-rate AMM-GDN (\cref{tab:s2_spatial}). Together with the $2\times2$ comparison (48.78 for mixed-rate AMM-GDN versus 48.29), AMM-GDN exceeds the separately trained Concat-MLP reference at all three spatial rates while reusing one 29.9M-parameter merger. \Cref{tab:mlp_native,tab:mlp_native_full} report the native-window models' detailed scores.

\begin{table*}[t]
\centering\footnotesize
\setlength{\tabcolsep}{3pt}
\renewcommand{\arraystretch}{1.0}
\caption{\textbf{Temporal compression and rate switching after Stage~2.} Left: Joint and Separate GDN trained at $T=2$, evaluated at three inference rates with fixed weights. Right: Temporal Concat-MLP and Joint GDN, both trained and evaluated at $T=4$. Bold marks the better score within each pairwise comparison.}
\label{tab:temporal_main}\label{tab:temporal}
\begin{tabular*}{\textwidth}{@{\extracolsep{\fill}}lrrrrrrrr@{}}
\toprule
 & \multicolumn{6}{c}{Trained at $T=2$} & \multicolumn{2}{c}{Trained at $T=4$} \\
\cmidrule(lr){2-7}\cmidrule(lr){8-9}
Inference $T$ & \multicolumn{2}{c}{2} & \multicolumn{2}{c}{4} & \multicolumn{2}{c}{8} & \multicolumn{2}{c}{4} \\
\cmidrule(lr){2-3}\cmidrule(lr){4-5}\cmidrule(lr){6-7}\cmidrule(lr){8-9}
Benchmark & Joint & Separate & Joint & Separate & Joint & Separate & Concat-MLP & Joint \\
\midrule
Video-MMMU & 58.11 & \textbf{58.56} & 57.44 & \textbf{57.89} & \textbf{57.89} & 57.67 & 57.00 & \textbf{58.22} \\
MMVU (val) & \textbf{60.50} & 59.20 & \textbf{60.30} & 59.00 & \textbf{59.90} & 57.50 & 60.30 & \textbf{61.40} \\
Video SimpleQA & \textbf{40.09} & 37.96 & \textbf{40.03} & 37.22 & \textbf{38.29} & 36.49 & \textbf{39.09} & 38.63 \\
MME-VideoOCR & \textbf{65.20} & 63.75 & \textbf{62.90} & 60.35 & \textbf{57.45} & 56.85 & \textbf{64.35} & 64.30 \\
LVBench & 51.84 & \textbf{54.36} & 49.26 & \textbf{51.52} & 44.42 & \textbf{47.58} & \textbf{52.68} & 52.23 \\
MLVU (MCQ) & 73.64 & \textbf{74.98} & 73.18 & \textbf{73.74} & 70.19 & \textbf{71.62} & \textbf{74.89} & 72.54 \\
Video-MME-v2 (Avg Acc) & 30.08 & \textbf{30.39} & 29.61 & \textbf{29.86} & \textbf{28.83} & 28.80 & 30.77 & \textbf{31.03} \\
MVBench & \textbf{64.22} & 63.65 & \textbf{62.74} & 61.94 & \textbf{60.32} & 59.69 & \textbf{63.24} & 62.54 \\
TVBench & \textbf{57.66} & 57.43 & \textbf{56.99} & 56.36 & 52.55 & \textbf{52.79} & \textbf{59.49} & 56.08 \\
TOMATO & 29.31 & \textbf{29.92} & \textbf{29.58} & 28.50 & \textbf{27.29} & 26.82 & \textbf{29.65} & 29.04 \\
\midrule
Video (10) & \textbf{53.07} & 53.02 & \textbf{52.20} & 51.64 & \textbf{49.71} & 49.58 & \textbf{53.15} & 52.60 \\
\bottomrule
\end{tabular*}

\end{table*}

\begin{table}[t]
\centering\footnotesize
\setlength{\tabcolsep}{3pt}
\caption{\textbf{Stage~1 design ablations.} \textbf{(a)} AMM-GDN resets its state for each window by default; w/ states carries it across windows within each image. \textbf{(b)} AMM-TTR head/state allocation ($H\times d_k\times d_v$), trained at $2\times2$ with weights fixed across inference windows. Bold marks the higher score in each column.}
\label{tab:memory_ablation}\label{tab:head_allocation}
\textit{(a) State reset}\par\smallskip
\begin{tabular*}{\linewidth}{@{\extracolsep{\fill}}lccc@{}}
\toprule
Configuration & All & Image & Video \\
\midrule
AMM-GDN & 34.56 & 30.10 & \textbf{43.49} \\
AMM-GDN w/ states & \textbf{34.57} & \textbf{30.30} & 43.11 \\
\bottomrule
\end{tabular*}
\par\medskip
\textit{(b) Head and state allocation}\par\smallskip
\setlength{\tabcolsep}{4pt}
\begin{tabular*}{\linewidth}{@{\extracolsep{\fill}}lccccc@{}}
\toprule
 & \multicolumn{3}{c}{$2\times2$} & $3\times3$ & $4\times4$ \\
\cmidrule(lr){2-4}
$H\times d_k\times d_v$ & All & Image & Video & All & All \\
\midrule
$16\times72\times12$ & \textbf{34.08} & \textbf{29.83} & 42.57 & \textbf{31.03} & 27.60 \\
$48\times68\times4$ & 33.86 & 29.41 & \textbf{42.77} & 30.94 & \textbf{27.69} \\
\bottomrule
\end{tabular*}

\end{table}

\subsection{Temporal Design and Rate Switching}
\label{sec:exp_temporal}

\paragraph{Joint and separate temporal memory.}
Joint GDN builds one memory from each tube of $Ts^2$ encoder features, and Separate GDN applies an eight-head temporal memory after spatial merging ($d_k=32$, $d_v=8$, width 2,048; 4.89M parameters); both remove the pre-ViT 3D convolution (\cref{sec:method_temporal}). With matched $T=2$ training, their 10-video means are similar at $T=2$ and $T=8$ (\cref{tab:temporal}). At $T=8$, Separate GDN scores higher on LVBench, MLVU, and TVBench and retains more of its $T=2$ score on five of ten families.

\paragraph{Rate switching and fixed-rate reference.}
With weights, spatial compression, and ViT attention window fixed, $T=4$ and $T=8$ retain 50\% and 25\% of the $T=2$ token count. From $T=4$ to $T=8$, Separate GDN loses fewer points on seven of ten families (mean drops: 2.06 versus 2.49). Over $T=2$ to $T=8$, mean drops are similar (3.44 for Separate versus 3.36 for Joint). Trained and evaluated at $T=4$, Joint GDN comes close to a Temporal Concat-MLP reference that is tied to the rate it is trained at (52.60 versus 53.15).

\begin{figure}[t]
\centering
\includegraphics[width=\linewidth]{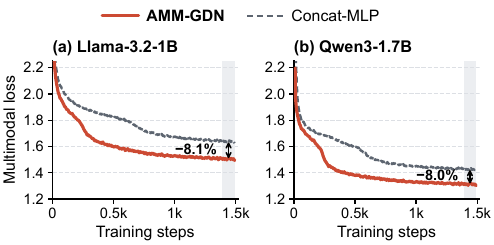}
\caption{\textbf{Stage~1 alignment across language backbones.} Multimodal loss over approximately 50B nominal tokens. Each backbone has its own panel because tokenizer differences make losses comparable only within a backbone. Curves show a trailing mean of ten training steps; the shaded band and arrow mark the final-100-step mean reduction.}
\label{fig:small_backbone_loss}
\end{figure}

\begin{table}[t]
\centering\footnotesize
\setlength{\tabcolsep}{2pt}
\caption{\textbf{Additional language backbones after Stage~1, 50B VL tokens.} Same four families and metrics for both backbones; the mean averages the four displayed scores. Bold marks the higher score per backbone (ties unbolded).}
\label{tab:small_backbone_eval}
\begin{tabular*}{\linewidth}{@{\extracolsep{\fill}}lrrrr@{}}
\toprule
 & \multicolumn{2}{c}{Llama-3.2-1B} & \multicolumn{2}{c}{Qwen3-1.7B} \\
\cmidrule(lr){2-3}\cmidrule(lr){4-5}
Benchmark & Concat-MLP & AMM-GDN & Concat-MLP & AMM-GDN \\
\midrule
MMMU-Pro & \textbf{17.63} & 17.60 & 20.40 & \textbf{21.71} \\
RealWorldQA & 46.38 & 46.38 & 42.41 & \textbf{48.23} \\
BabyVision & 8.51 & \textbf{9.28} & 7.99 & \textbf{8.25} \\
ODinW-13 & 1.53 & \textbf{9.08} & 0.47 & \textbf{18.85} \\
\midrule
Mean (4) & 18.51 & \textbf{20.59} & 17.82 & \textbf{24.26} \\
\bottomrule
\end{tabular*}

\end{table}

\begin{figure}[t]
\centering
\includegraphics[width=\linewidth]{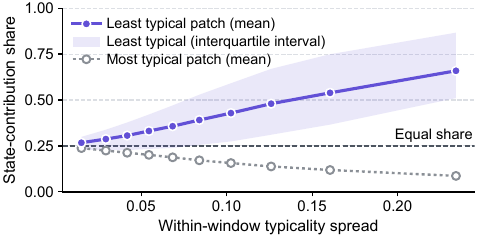}
\caption{\textbf{AMM-GDN assigns larger state contributions to less typical patches.} Spread is the within-window maximum minus minimum typicality. Curves show mean normalized contribution norms by spread decile. Shading is the least-typical patch's interquartile interval; the dashed line marks equal allocation (0.25).}
\label{fig:latent}
\end{figure}

\subsection{Ablation Studies}
\label{sec:exp_ablation}

All ablations use Stage~1 training at native $2\times2$ unless noted.

\paragraph{Memory construction rule.}
AMM-Bilinear keeps the projections, positional table, and normalized readout of AMM-TTR and AMM-GDN but averages key--value outer products (\cref{eq:bilinear_state}). It reaches and sustains Concat-MLP's final smoothed alignment loss after 1,220 steps, versus 530 for AMM-TTR and 430 for AMM-GDN. Its Stage~1 mean of 32.97 lies between Concat-MLP (\pubSOneMlpAll{}) and AMM-TTR/AMM-GDN (\pubSOneTtrAll{}/\pubSOneGdnAll{}; \cref{tab:full_s1}): simple accumulation already improves over Concat-MLP, and AMM-TTR and AMM-GDN gain further.

\paragraph{State reset.}
To test whether neighboring windows benefit from shared memory, we carry AMM-GDN's state across windows within each image. This changes the overall mean by only 0.01 (\cref{tab:memory_ablation}a). We therefore reset the state for each window, which allows windows to be processed independently and avoids sequential dependencies across the image.

\paragraph{Head and state allocation.}
Window size bounds the rank of a fitted memory: $\operatorname{rank}(S)\le\min(n,d_k,d_v)$. At native $2\times2$, the 16-head ($16\times72\times12$, 13,824 state entries) and 48-head ($48\times68\times4$, 13,056 entries) AMM-TTR configurations both have per-head rank at most 4 and score 34.08 and 33.86 (\cref{tab:head_allocation}b). At $3\times3$ and $4\times4$, the 16-head configuration permits ranks up to 9 and 12, whereas the 48-head configuration remains capped at 4 by $d_v$; scores remain similar (31.03 versus 30.94 and 27.60 versus 27.69). Although scores are similar at the rates tested, we keep the 16-head configuration because its rank capacity grows with window size without changing the merger parameters.

\paragraph{Additional language backbones.}
We repeat Stage~1 with frozen Llama-3.2-1B~\cite{meta2024llama32oneb} and Qwen3-1.7B~\cite{qwen2025onepointsevenb} base models, each paired with Concat-MLP or AMM-GDN and the same SoViT-400m initialization. The four runs train for 1,491 steps (approximately 50B VL tokens) with the main Stage~1 batch size, sequence length, and learning-rate range. Using the main experiment's overall-loss criterion, AMM-GDN reaches Concat-MLP's final target in 400 and 360 steps, respectively, versus a Concat-MLP endpoint of 1,490 steps ($3.73\times$ and $4.14\times$ fewer; \cref{sec:app_full_public}). It also lowers the final 100-step mean multimodal loss by 8.1\% and 8.0\%, respectively (\cref{fig:small_backbone_loss}). On four representative families covering multimodal understanding, perception and reasoning, and detection, evaluated with unchanged prompts and scoring (\cref{tab:small_backbone_eval}), the mean rises from 18.51 to 20.59 with Llama-3.2-1B and from 17.82 to 24.26 with Qwen3-1.7B, led by ODinW-13 (1.53 to 9.08 and 0.47 to 18.85). With Qwen3-1.7B, AMM-GDN improves on all four families; with Llama-3.2-1B, it improves on BabyVision and ODinW-13, ties on RealWorldQA (46.38), and trails slightly on MMMU-Pro (17.60 versus 17.63).

\subsection{Memory Allocation Analysis}
\label{sec:exp_allocation}

To examine how AMM-GDN allocates its memory across patches, we unroll the recurrence into the exact terminal-state decomposition $S_n=\sum_{i=1}^n c_i v_i^\top$ (\cref{sec:app_mechanism}) and define each patch's state-contribution share as $\|c_i v_i^\top\|_F / \sum_{j=1}^n \|c_j v_j^\top\|_F$, averaged across heads.

We measure a patch's typicality as its mean cosine similarity to the other three merger-input features in its $2\times2$ window. The least typical patch receives the largest share in 63.9\% of windows. In the top quartile of within-window typicality spread, its mean share is 0.578 versus 0.109 for the most typical, a $5.31\times$ ratio (\cref{fig:latent}). Weighting patches by the write gate $\beta_i$ alone selects the least typical patch in 60.9\% of windows ($4.57\times$ ratio), and shares are uncorrelated with pixel-gradient magnitude ($\rho=+0.07$). Per-patch write gating therefore drives allocation toward locally atypical encoder features rather than raw edge strength (\cref{sec:app_mechanism}).

\section{Conclusion}
\label{sec:conclusion}

We introduced Associative Memory Mergers (AMM), visual connectors that summarize each local window in a fixed-size multi-head key--value memory, so that no parameter shape depends on the merging window. With frozen backbone blocks, gated delta updates (AMM-GDN) reach Concat-MLP's final alignment loss in approximately $3.7$--$7\times$ fewer steps across three language backbones. After mixed-rate joint training, a single 29.9M-parameter AMM-GDN checkpoint serves $2\times2$, $3\times3$, and $4\times4$ windows and outperforms separately trained native-window Concat-MLP references of up to 377.5M parameters at all three rates; temporal grouping likewise switches across $T=2,4,8$ with fixed weights. Exact state decomposition further shows that the learned write gates allocate larger state shares to locally atypical patches. For agentic models that read dense GUI screenshots in one step and skim long videos in the next, AMM makes the compression rate a per-input choice at deployment rather than a design-time commitment.

\paragraph{Future work.}
Because switching needs no retraining, the rate can be exposed to the agent as an action: it could skim a screen or video at $4\times4$ and re-read a region at $2\times2$ only when a step such as grounding requires it. Beyond an explicit action, learning input- or region-adaptive rate selection would remove the need to specify $s$ and $T$ externally and would allow spatially non-uniform compression for fine-grained regions such as text and GUI elements. Integrating AMM into intermediate ViT layers could compress visual tokens during encoding and reduce vision-encoder FLOPs.



{\small
  \bibliographystyle{ieeenat_fullname}
  \bibliography{references,benchmark_references}
}

\clearpage

\appendix

\section{AMM Pseudocode}
\label{sec:app_algorithm}
All three spatial memory construction rules share the same projection and normalized readout. Algorithm~\ref{alg:amm} describes one window; windows and heads can be processed independently.

\begin{algorithm}[H]
  \caption{AMM merging of one local window, in Python-style notation. The three construction rules are defined in \cref{sec:method_rules}; \texttt{rule} selects one of them and is fixed for a model. Heads are independent and run in parallel.}
  \label{alg:amm}
\begin{lstlisting}[style=ammcode]
# x: [n, D] spatial window; n = s*s
# P_s0: learned [s0, s0, D] base grid (s0=2)
P_s = bilinear_resize(P_s0, (s, s))
u = x + P_s.reshape(n, D)         # [n, D]

def head(h):
  # projection, row-wise l2norm; no biases
  K = l2norm(u @ W_K[h].T)        # [n, d_k]
  V = silu(u @ W_V[h].T)          # [n, d_v]
  # memory construction
  if rule == "bilinear":
    S = K.T @ V / n               # [d_k, d_v]
  elif rule == "ttr":
    G = K @ K.T                   # [n, n]
    S = K.T @ solve(G + n*lam*eye(n), V)
  else:                           # gdn
    a, b = sigmoid(u @ W_g[h].T).T
    S = zeros(d_k, d_v)           # reset
    for i in range(n):            # scan order
      S = a[i] * S                # decay
      e = V[i] - S.T @ K[i]       # residual
      S += b[i] * outer(K[i], e)  # write
  return rms_norm(S).flatten()

# readout
S_all = concat([head(h) for h in range(H)])
z = W_o @ S_all             # [D_o]
\end{lstlisting}
\end{algorithm}

\section{Mechanism Analysis}
\label{sec:app_mechanism}

\paragraph{Batch regression and the dual solution.}
For each head, hold the projected keys and values fixed while constructing the memory. The ridge objective in \cref{eq:ridge_obj} has gradient
\begin{equation}
  \nabla_S\mathcal{L}(S)=\frac{1}{n}K^\top(KS-V)+\lambda S.
  \label{eq:ridge_gradient}
\end{equation}
At $S=0$, a unit gradient step gives $-\nabla_S\mathcal{L}(0)=K^\top V/n$, exactly the AMM-Bilinear state. Setting the gradient to zero instead gives
\begin{equation}
  \begin{aligned}
    (K^\top K+n\lambda I_{d_k})S &= K^\top V,\\
    S_{\mathrm{ttr}} &= (K^\top K+n\lambda I_{d_k})^{-1}K^\top V.
  \end{aligned}
  \label{eq:ttr_primal}
\end{equation}
Let $M_{\mathrm{p}}=K^\top K+n\lambda I_{d_k}$ and $M_{\mathrm{d}}=KK^\top+n\lambda I_n$. Both are positive definite for $\lambda>0$. The identity $M_{\mathrm{p}}K^\top=K^\top M_{\mathrm{d}}$ gives $M_{\mathrm{p}}^{-1}K^\top=K^\top M_{\mathrm{d}}^{-1}$, converting \cref{eq:ttr_primal} into the dual solution in \cref{eq:ttr_state}. The factor $n\lambda$ follows from averaging the squared residuals over $n$ pairs in \cref{eq:ridge_obj}. This form requires an $n\times n$ linear solve.

\paragraph{Gated delta updates as local regression.}
For the current key--value pair, define the squared retrieval error $\ell_i$. Its gradient and the resulting update at the decayed state are
\begin{equation}
  \begin{aligned}
    \ell_i(S) &= \tfrac12\|S^\top k_i-v_i\|_2^2,\\
    \nabla_S\ell_i(S) &= k_i(k_i^\top S-v_i^\top),\\
    S_i &= \widetilde{S}_i-\beta_i\nabla_S\ell_i(\widetilde{S}_i)\\
        &= \widetilde{S}_i+\beta_i k_i e_i^\top.
  \end{aligned}
  \label{eq:gdn_local_regression}
\end{equation}
Here $\widetilde{S}_i=\alpha_iS_{i-1}$ and $e_i=v_i-\widetilde{S}_i^\top k_i$ as in \cref{eq:gdn_decay,eq:gdn_residual}. The input-dependent gates set the state retention $\alpha_i$ and gradient step size $\beta_i$. Recursing from $S_0=0$ constructs the order-dependent terminal memory $S_n$, which is normalized and read out through \cref{eq:state_rms,eq:readout}.

\paragraph{Exact per-token decomposition.}
Every AMM state can be written as $S=\sum_{i=1}^n c_i v_i^\top$. For AMM-Bilinear, $c_i=k_i/n$; for AMM-TTR, $c_i$ is the $i$-th column of $K^\top(G+n\lambda I_n)^{-1}$. For AMM-GDN, substituting the residual into the update gives $S_i=A_iS_{i-1}+\beta_i k_i v_i^\top$, where $A_i=\alpha_i(I_{d_k}-\beta_i k_i k_i^\top)$. Starting from $S_0=0$, $S_1=\beta_1k_1v_1^\top$ and $S_2=A_2\beta_1k_1v_1^\top+\beta_2k_2v_2^\top$; repeated substitution gives
\begin{equation}
  S_n = \sum_{i=1}^{n} c_i v_i^{\top},
  \quad
  c_i = A_n A_{n-1}\cdots A_{i+1}\,\beta_i k_i,
  \label{eq:exact_token_attrib}
\end{equation}
where the empty product for $i=n$ is $I_{d_k}$, so $c_i$ depends on subsequent keys and gates as well as scan position. Each rank-one term has Frobenius norm $\|c_i v_i^\top\|_F=\|c_i\|_2\|v_i\|_2$, and the normalized shares $\|c_i v_i^\top\|_F / \sum_{j=1}^n \|c_j v_j^\top\|_F$ measure the relative magnitude of each patch's term in $S_n$ (for non-orthogonal terms, $\sum_{i=1}^n \|c_i v_i^\top\|_F \neq \|S_n\|_F$).

\paragraph{Role of gating in state allocation.}
Complementing \cref{sec:exp_allocation} (\cref{fig:latent}), in the bottom quartile of within-window typicality spread, mean state-contribution shares are 0.282 for the least typical patch and 0.228 for the most typical patch. Across all windows, mean shares decrease monotonically from 0.405 to 0.234, 0.188, and 0.174 from least to most typical patch, with a mean within-window rank correlation of $\rho=-0.41$.

Per-patch write gates drive most of this allocation. The head-mean median $\beta_i$ is 0.008; for unit-length keys, subsequent deflation factors $(I_{d_k}-\beta_j k_j k_j^\top)$ reduce an earlier vector's norm by at most $1-\prod_{j>i}(1-\beta_j)$ before scalar decay, a bound with a median of 2.8\% for $i=1$. Using $\beta_i$ alone as the per-patch weight selects the least typical patch in 60.9\% of windows (versus 63.9\% for the full state decomposition) and yields a top-quartile share ratio of $4.57\times$ (versus $5.31\times$), while scalar decay and subsequent deflations account for the remaining gap. State-contribution shares are nearly uncorrelated with value-space novelty ($\rho=-0.02$) and local pixel-gradient magnitude ($\rho=+0.07$), showing that write gating responds to atypicality in the merger-input features rather than raw edge strength.

\section{Compute Cost}
\label{sec:app_cost}

We count a multiply-accumulate as two FLOPs and include the merger's linear maps and memory construction; the positional-table addition and the normalizations are negligible. For Concat-MLP with hidden width $s^2D$, the cost per output token is twice its parameter count, $2(s^4D^2+s^2DD_o)$. For AMM, the cost per output token is $2nD(Hd_k+Hd_v+2H)$ for the key, value, and gate projections, plus $2Hd_kd_vD_o$ for the readout, plus the construction rule: about $5nHd_kd_v$ for the $n$ gated delta updates, or the $n\times n$ Gram matrix, linear solve, and back-projection for ridge regression. With $D=1152$, $D_o=2048$, $H=16$, $d_k=72$, and $d_v=12$, the readout dominates (56.6 MFLOPs per token), and memory construction is at most 1.1\% of the merger's cost even at $4\times4$ (\cref{tab:compute_cost}). AMM-TTR and AMM-GDN differ by less than 1\%. Max Pooling and Single-Query Resampler apply a two-layer MLP of the same form to one $D$-dimensional vector per window, with hidden width set to match 30.7M parameters, so their MLP cost is twice the parameter count at every window; the reduction itself ($nD$ comparisons for max pooling; $4nD$ for single-query attention scores and weighted sum, plus any key and value projections) is excluded from \cref{tab:compute_cost}.

\begin{table}[t]
\centering\footnotesize
\setlength{\tabcolsep}{4pt}
\caption{\textbf{Merger FLOPs across windows.} Per input patch is per output token divided by $n=s^2$. Concat-MLP entries are separately trained native-window models with 30.7M, 128.7M, and 377.5M parameters; the other rows are one model each (30.7M for Max Pooling and Single-Query Resampler, 29.9M for AMM-GDN) evaluated at three windows. Max Pooling and Single-Query Resampler share one row and count the MLP only (see text).}
\label{tab:compute_cost}
\begin{tabular*}{\linewidth}{@{\extracolsep{\fill}}lrrr@{}}
\toprule
Merger & $2\times2$ & $3\times3$ & $4\times4$ \\
\midrule
\multicolumn{4}{@{}l}{\textit{MFLOPs per output token}} \\
Concat-MLP (native) & 61.3 & 257.5 & 755.0 \\
Max Pooling / Resampler & 61.3 & 61.3 & 61.3 \\
AMM-GDN & 69.6 & 85.8 & 108.5 \\
\midrule
\multicolumn{4}{@{}l}{\textit{MFLOPs per input patch}} \\
Concat-MLP (native) & 15.3 & 28.6 & 47.2 \\
Max Pooling / Resampler & 15.3 & 6.8 & 3.8 \\
AMM-GDN & 17.4 & 9.5 & 6.8 \\
\bottomrule
\end{tabular*}
\end{table}

Per output token, AMM-GDN costs 14\% more than Concat-MLP at $2\times2$ and than the pooling and resampling baselines at every window, because it projects all $n$ features instead of one reduced vector and its parameter-matched readout is wider than the second MLP layer; per input patch the gap is 2.1 MFLOPs at $2\times2$ and 3.0 at $4\times4$. At $3\times3$ and $4\times4$, the native Concat-MLP grows with $s^4$, whereas AMM grows only linearly in $n$ through the projections, so AMM-GDN is 3 to 7 times cheaper per token. In every case the merger costs less than 2.2\% of the vision encoder's roughly 0.8 GFLOPs per patch (400M parameters) and less than 2\% of the language model's roughly 6 GFLOPs per token (3B active parameters), so merger choice does not materially change end-to-end compute. The gated delta scan is sequential over the $n$ features of a window, but it operates on $d_k\times d_v$ states and runs across all windows and heads in parallel.

\section{Evaluation Protocol}
\label{sec:app_public}

\paragraph{Family aggregation.}
All, Image, and Video report unweighted means over 30, 20, and 10 public benchmark families, respectively, with identical family weights across training stages and compression rates. Within multi-condition families, we average the official conditions before computing family means: MMMU-Pro (Standard and Vision), MMBench v1.1 (CN and EN), OCRBench v2 (English and Chinese), and UNIKIE-BENCH (official constrained and open tracks covering 11 and 8 groups across 6,133 examples, averaging group F1 within each track with equal track weights).

\paragraph{Task-specific scoring.}
For Video-MME-v2, we report official per-question average accuracy (Avg Acc) on the 0--100 scale, averaged across the with-subtitle and without-subtitle conditions; the leaderboard's four-question group score (Non-Lin) is not included in All or Video. For Ref-Adv-s, all models and inference rates use the same coordinate parser, preserving valid JSON outputs and otherwise extracting the first four-number coordinate list or bounding-box token on the 0--1000 scale at first-box IoU $\ge 0.5$. ODinW-13 reports mean AP across its 13 detection datasets; COCO (Rex-Omni) reports F1 averaged over IoU thresholds; VisFactor, OCRBench, OCRBench v2, and TOMATO use their official overall or normalized scores; and all remaining benchmarks report accuracy on the 0--100 scale.

\section{Additional and Per-Benchmark Results}
\label{sec:app_full_public}\label{sec:app_mlp_native}

\begin{table*}[t]
\centering\small
\setlength{\tabcolsep}{6pt}
\caption{\textbf{Native-window Concat-MLP references.} Each row is a separately trained model. All is the mean of 30 benchmark families; Image, Video, GUI, and OCR contain 20, 10, 3, and 4 families. S1 and S2 denote Stage~1 and Stage~2; domain scores use Stage~2 at 6,000 steps.}
\label{tab:mlp_native}
\begin{tabular}{lrrrrrrr}
\toprule
Window & Params (M) & S1 All & S2 All & Image & Video & GUI & OCR \\
\midrule
$2\times2$ & 30.7 & 31.72 & 48.29 & 46.04 & 52.81 & 39.30 & 58.52 \\
$3\times3$ & 128.7 & 30.83 & 45.60 & 43.15 & 50.51 & 34.27 & 54.01 \\
$4\times4$ & 377.5 & 30.24 & 44.22 & 41.30 & 50.07 & 28.97 & 50.29 \\
\bottomrule
\end{tabular}

\end{table*}

\begin{table*}[!t]
\centering\small
\setlength{\tabcolsep}{8pt}
\caption{\textbf{Per-benchmark native-window Concat-MLP results at Stage~2, 6,000 steps.} All columns follow the 30-family evaluation protocol in \cref{sec:app_public}.}
\label{tab:mlp_native_full}
\begin{tabular}{lrrr}
\toprule
Benchmark & \shortstack{Concat-MLP\\$2\times2$} & \shortstack{Concat-MLP\\$3\times3$} & \shortstack{Concat-MLP\\$4\times4$} \\
\midrule
MMMU-Pro & 40.95 & 38.90 & 37.08 \\
MMStar & 61.00 & 60.73 & 57.47 \\
MMBench v1.1 & 78.27 & 78.46 & 77.04 \\
VisualPuzzles & 35.70 & 34.67 & 33.13 \\
RealWorldQA & 71.91 & 70.21 & 66.81 \\
BLINK & 56.59 & 56.11 & 54.56 \\
VisFactor & 15.62 & 14.40 & 14.95 \\
BabyVision & 14.18 & 13.92 & 14.43 \\
SimpleVQA & 46.52 & 45.93 & 45.09 \\
WorldVQA & 16.13 & 14.87 & 14.77 \\
CharXiv (reasoning) & 42.10 & 39.50 & 40.00 \\
OCRBench & 81.10 & 77.50 & 75.80 \\
OCRBench v2 & 54.58 & 50.32 & 47.71 \\
UNIKIE-BENCH & 56.29 & 48.74 & 37.63 \\
ODinW-13 & 40.97 & 38.08 & 36.52 \\
COCO (Rex-Omni) & 43.91 & 38.59 & 43.56 \\
Ref-Adv-s & 47.02 & 39.23 & 42.47 \\
ScreenSpot-Pro & 42.44 & 37.38 & 30.99 \\
UI-Vision & 23.49 & 22.49 & 18.65 \\
OSWorld-G & 51.96 & 42.94 & 37.25 \\
Video-MMMU & 58.33 & 54.67 & 53.78 \\
MMVU (val) & 61.90 & 58.30 & 58.30 \\
Video SimpleQA & 39.23 & 39.16 & 39.09 \\
MME-VideoOCR & 64.25 & 61.50 & 59.35 \\
LVBench & 51.71 & 46.80 & 47.19 \\
MLVU (MCQ) & 73.00 & 70.84 & 70.65 \\
Video-MME-v2 (Avg Acc) & 29.30 & 28.89 & 28.31 \\
MVBench & 63.45 & 60.87 & 60.22 \\
TVBench & 58.02 & 54.57 & 54.61 \\
TOMATO & 28.91 & 29.51 & 29.18 \\
\midrule
All (30) & 48.29 & 45.60 & 44.22 \\
\bottomrule
\end{tabular}

\end{table*}

\paragraph{Alignment-step comparisons.}
For all three backbones, we sample the overall training loss every ten steps and apply a trailing ten-sample mean. The target is each backbone's final smoothed Concat-MLP loss; the AMM-GDN crossing must remain at or below this target through the end of the run. The final sampled baseline steps are 3,000 for Qwen3.5-25B-A3B and 1,490 for Llama-3.2-1B and Qwen3-1.7B (the latter runs end at step 1,491). Dividing these endpoints by the sustained crossings gives $3000/430\approx6.98$, $1490/400\approx3.73$, and $1490/360\approx4.14$, respectively. Each ratio uses its own backbone's baseline and training budget (100B versus 50B VL tokens). These are training-step ratios, not elapsed-time measurements. The multimodal-loss reductions in \cref{fig:small_backbone_loss} are a separate metric; that figure uses ten actual steps for smoothing.\par\medskip

\Cref{tab:mlp_native,tab:mlp_native_full} detail the separately trained native-window Concat-MLP references from \cref{sec:exp_flex}, where each model uses its native window ($2\times2$, $3\times3$, or $4\times4$) throughout Stage~1, Stage~2, and inference. Finally, \cref{tab:full_s1,tab:full_s2} provide per-benchmark native-$2\times2$ results after Stage~1 and Stage~2, and \cref{tab:full_spatial_fixed} reports fixed-$2\times2$-trained spatial rate switching alongside the mixed-rate results in \cref{tab:full_spatial_mixed}.


\begin{table*}[p]
\centering\small
\setlength{\tabcolsep}{2pt}
\caption{\textbf{Per-benchmark alignment results after Stage~1.} All models use native $2\times2$ compression. The backbone blocks are frozen; only the merger, its local positional table, and the vision positional embeddings are trained. Bold and underline mark the best and second-best scores; ties share marks.}
\label{tab:full_s1}
\begin{tabular*}{\textwidth}{@{\extracolsep{\fill}}lrrrrrr@{}}
\toprule
Benchmark & \shortstack{Concat-\\MLP} & \shortstack{Max\\Pooling} & \shortstack{Single-Query\\Resampler} & \shortstack{AMM-\\Bilinear} & \shortstack{AMM-\\TTR} & \shortstack{AMM-\\GDN} \\
\midrule
MMMU-Pro & 28.47 & \textbf{31.82} & \underline{31.36} & 28.90 & 29.77 & 30.78 \\
MMStar & 48.40 & 50.07 & 50.07 & 50.33 & \underline{51.00} & \textbf{51.20} \\
MMBench v1.1 & 64.50 & \underline{65.23} & \textbf{65.28} & 63.72 & 63.68 & 63.63 \\
VisualPuzzles & 30.74 & 30.82 & \textbf{32.11} & \underline{31.08} & 30.48 & 30.05 \\
\addlinespace[2pt]
RealWorldQA & 63.97 & \textbf{64.96} & \underline{64.82} & 61.99 & 62.84 & 60.28 \\
BLINK & 44.10 & \underline{46.37} & \textbf{47.27} & 42.97 & 43.86 & 44.77 \\
VisFactor & 0.57 & 0.16 & 0.66 & \textbf{3.12} & \underline{2.84} & 1.00 \\
BabyVision & 11.08 & \textbf{13.66} & 11.60 & \underline{12.63} & 12.37 & 10.57 \\
\addlinespace[2pt]
SimpleVQA & 38.17 & 39.75 & \textbf{41.78} & 38.07 & 39.51 & \underline{40.20} \\
WorldVQA & 12.53 & 13.43 & 13.47 & 13.67 & \underline{14.30} & \textbf{14.50} \\
\addlinespace[2pt]
CharXiv (reasoning) & 26.30 & 26.50 & 26.50 & 24.60 & \underline{27.20} & \textbf{28.80} \\
OCRBench & 61.50 & 61.50 & 59.80 & \textbf{64.20} & 63.10 & \underline{64.00} \\
OCRBench v2 & 31.17 & 35.55 & 34.02 & 34.56 & \underline{35.77} & \textbf{36.38} \\
UNIKIE-BENCH & 6.63 & 13.73 & 12.94 & 18.38 & \textbf{25.00} & \underline{19.07} \\
\addlinespace[2pt]
ODinW-13 & 26.83 & 27.97 & 27.75 & \textbf{30.18} & 25.79 & \underline{29.94} \\
COCO (Rex-Omni) & 20.49 & 19.60 & 14.92 & 21.82 & \underline{21.87} & \textbf{25.33} \\
Ref-Adv-s & 11.12 & \underline{16.99} & 15.85 & 10.07 & \textbf{20.05} & \textbf{20.05} \\
\addlinespace[2pt]
ScreenSpot-Pro & 4.49 & 5.88 & 5.19 & 9.74 & \underline{9.99} & \textbf{10.69} \\
UI-Vision & 1.68 & 2.14 & 1.92 & \underline{4.60} & 4.03 & \textbf{5.91} \\
OSWorld-G & 7.84 & 8.43 & 6.67 & 10.98 & \underline{13.14} & \textbf{14.90} \\
\midrule
Video-MMMU & 39.78 & 39.11 & 38.56 & 40.00 & \underline{40.33} & \textbf{44.33} \\
MMVU (val) & 48.00 & 43.70 & 47.80 & 48.90 & \underline{53.10} & \textbf{55.20} \\
Video SimpleQA & 33.09 & \underline{33.62} & 32.82 & 30.55 & 32.76 & \textbf{34.29} \\
MME-VideoOCR & 47.20 & \underline{49.85} & 49.50 & 49.55 & 49.20 & \textbf{49.95} \\
LVBench & 41.19 & 41.38 & \textbf{44.03} & 40.41 & 41.38 & \underline{41.70} \\
MLVU (MCQ) & 63.02 & 63.66 & 63.48 & 61.41 & \textbf{64.86} & \underline{64.49} \\
Video-MME-v2 (Avg Acc) & 22.34 & 21.92 & 22.23 & 22.33 & \underline{22.91} & \textbf{25.11} \\
MVBench & 51.43 & 51.20 & 52.28 & 51.93 & \textbf{53.91} & \underline{52.63} \\
TVBench & 42.61 & 42.93 & 43.29 & \underline{44.48} & \textbf{46.06} & 43.33 \\
TOMATO & 22.30 & 23.45 & 18.87 & \textbf{24.06} & 21.23 & \underline{23.85} \\
\midrule
All (30) & 31.72 & 32.85 & 32.56 & 32.97 & \underline{34.08} & \textbf{34.56} \\
\bottomrule
\end{tabular*}
\end{table*}

\begin{table*}[p]
\centering\small
\setlength{\tabcolsep}{2pt}
\caption{\textbf{Per-benchmark results after joint training.} All models use native $2\times2$ compression. Bold and underline mark the best and second-best scores; ties share marks.}
\label{tab:full_s2}
\begin{tabular*}{\textwidth}{@{\extracolsep{\fill}}lrrrrr@{}}
\toprule
Benchmark & \shortstack{Concat-\\MLP} & \shortstack{Max\\Pooling} & \shortstack{Single-Query\\Resampler} & \shortstack{AMM-\\TTR} & \shortstack{AMM-\\GDN} \\
\midrule
MMMU-Pro & 40.95 & \textbf{42.34} & 40.38 & 39.74 & \underline{41.04} \\
MMStar & 61.00 & \textbf{62.00} & \underline{61.47} & \textbf{62.00} & 61.27 \\
MMBench v1.1 & 78.27 & 78.68 & 77.77 & \underline{78.78} & \textbf{79.32} \\
VisualPuzzles & 35.70 & 35.70 & \underline{35.79} & \textbf{36.82} & 35.70 \\
\addlinespace[2pt]
RealWorldQA & \textbf{71.91} & 69.93 & 69.36 & 70.50 & \underline{71.21} \\
BLINK & 56.59 & 56.63 & 56.88 & \textbf{57.91} & \underline{57.28} \\
VisFactor & \underline{15.62} & 14.04 & 14.71 & \textbf{16.88} & 15.24 \\
BabyVision & 14.18 & \textbf{15.21} & 11.60 & \underline{14.69} & 14.18 \\
\addlinespace[2pt]
SimpleVQA & 46.52 & 46.62 & \underline{47.31} & 46.91 & \textbf{47.75} \\
WorldVQA & \underline{16.13} & 16.03 & 15.20 & \textbf{16.47} & 14.80 \\
\addlinespace[2pt]
CharXiv (reasoning) & 42.10 & 40.30 & 42.10 & \textbf{43.70} & \underline{42.20} \\
OCRBench & \textbf{81.10} & 80.50 & 80.60 & 79.00 & \underline{80.80} \\
OCRBench v2 & 54.58 & \underline{55.07} & 54.44 & 53.82 & \textbf{55.29} \\
UNIKIE-BENCH & 56.29 & 50.34 & \underline{58.07} & 55.06 & \textbf{58.79} \\
\addlinespace[2pt]
ODinW-13 & \textbf{40.97} & 38.42 & \underline{40.02} & 38.63 & 38.12 \\
COCO (Rex-Omni) & 43.91 & 45.96 & \underline{46.90} & \textbf{47.88} & 45.85 \\
Ref-Adv-s & 47.02 & 47.64 & 46.58 & \textbf{48.16} & \underline{47.81} \\
\addlinespace[2pt]
ScreenSpot-Pro & 42.44 & 43.52 & \textbf{45.41} & 44.91 & \underline{45.03} \\
UI-Vision & 23.49 & \underline{25.61} & 24.95 & 25.52 & \textbf{27.83} \\
OSWorld-G & 51.96 & \underline{52.35} & \underline{52.35} & 51.18 & \textbf{52.75} \\
\midrule
Video-MMMU & 58.33 & \textbf{58.78} & 57.89 & 57.89 & \underline{58.44} \\
MMVU (val) & \textbf{61.90} & \underline{61.80} & 60.20 & 58.80 & 60.90 \\
Video SimpleQA & \underline{39.23} & \textbf{40.09} & 39.03 & 38.03 & 38.96 \\
MME-VideoOCR & \textbf{64.25} & \underline{64.15} & 63.45 & 63.20 & 63.25 \\
LVBench & \textbf{51.71} & \underline{51.65} & 51.52 & 51.58 & 50.74 \\
MLVU (MCQ) & \textbf{73.00} & 72.59 & 71.90 & \underline{72.72} & 71.16 \\
Video-MME-v2 (Avg Acc) & 29.30 & 30.53 & 29.08 & \textbf{30.91} & \underline{30.64} \\
MVBench & 63.45 & \underline{63.72} & \textbf{64.30} & 62.52 & 63.55 \\
TVBench & \textbf{58.02} & \underline{57.86} & 57.50 & 57.15 & 56.12 \\
TOMATO & 28.91 & \textbf{30.59} & 28.50 & \underline{29.72} & 29.25 \\
\midrule
All (30) & 48.29 & 48.29 & 48.18 & \underline{48.37} & \textbf{48.51} \\
\bottomrule
\end{tabular*}
\end{table*}

\begin{table*}[p]
\centering\footnotesize
\setlength{\tabcolsep}{2pt}
\caption{\textbf{Spatial rate switching after joint training at $2\times2$.} Each model keeps its weights fixed across inference windows. Relative token fractions use $2\times2$ at a fixed patch grid as the reference. Bold and underline mark the best and second-best scores within each inference-rate block. Native-rate scores appear in \cref{tab:full_s2}.}
\label{tab:full_spatial_fixed}
\begin{tabular*}{\textwidth}{@{\extracolsep{\fill}}lrrrrrrrr@{}}
\toprule
 & \multicolumn{4}{c}{Inference: $3\times3$ (44.4\% tokens)} & \multicolumn{4}{c}{Inference: $4\times4$ (25\% tokens)} \\
\cmidrule(lr){2-5}\cmidrule(lr){6-9}
Benchmark & Max Pooling & Resampler & AMM-TTR & AMM-GDN & Max Pooling & Resampler & AMM-TTR & AMM-GDN \\
\midrule
MMMU-Pro & 38.35 & \textbf{39.54} & 38.15 & \underline{39.08} & 33.67 & 34.13 & \textbf{35.69} & \underline{34.94} \\
MMStar & \underline{59.80} & 58.53 & \textbf{60.53} & 59.13 & 54.60 & 54.93 & \textbf{57.07} & \underline{56.00} \\
MMBench v1.1 & 76.31 & 75.94 & \underline{77.54} & \textbf{77.91} & 73.61 & 72.42 & \underline{74.11} & \textbf{74.29} \\
VisualPuzzles & \textbf{36.90} & 35.36 & \underline{35.79} & 34.59 & \textbf{35.53} & 32.28 & \underline{33.90} & 33.30 \\
\addlinespace[2pt]
RealWorldQA & 67.23 & 65.82 & \underline{68.37} & \textbf{70.21} & 65.53 & 64.96 & \underline{67.23} & \textbf{67.80} \\
BLINK & \textbf{56.21} & 55.28 & 54.64 & \underline{55.50} & \textbf{54.29} & \underline{54.16} & 53.63 & 51.98 \\
VisFactor & \underline{14.60} & 12.62 & \textbf{14.75} & 13.83 & \underline{14.62} & 13.18 & 13.44 & \textbf{15.07} \\
BabyVision & \textbf{14.18} & \underline{13.66} & \textbf{14.18} & 11.08 & 11.34 & 11.86 & \textbf{14.69} & \underline{13.14} \\
\addlinespace[2pt]
SimpleVQA & 44.54 & \textbf{45.58} & 44.94 & \underline{45.19} & \underline{42.22} & 41.93 & 40.79 & \textbf{42.42} \\
WorldVQA & 13.73 & 13.33 & \underline{14.70} & \textbf{14.93} & 11.57 & 12.23 & \underline{12.27} & \textbf{13.13} \\
\addlinespace[2pt]
CharXiv (reasoning) & 36.70 & 37.80 & \underline{40.10} & \textbf{40.70} & 32.00 & \underline{34.20} & \textbf{35.60} & 33.50 \\
OCRBench & 73.20 & \underline{74.40} & 73.90 & \textbf{75.30} & 58.10 & \textbf{62.80} & \underline{62.00} & 60.50 \\
OCRBench v2 & 45.76 & 46.92 & \underline{47.55} & \textbf{47.69} & 33.66 & 36.17 & \textbf{37.58} & \underline{36.69} \\
UNIKIE-BENCH & 42.04 & \textbf{48.44} & \underline{48.33} & 48.23 & 26.14 & \underline{34.25} & \textbf{35.70} & 33.63 \\
\addlinespace[2pt]
ODinW-13 & 36.61 & \underline{37.10} & \textbf{38.22} & 35.82 & 33.03 & 33.00 & \textbf{36.66} & \underline{33.39} \\
COCO (Rex-Omni) & 40.51 & 42.42 & \textbf{42.62} & \underline{42.47} & 33.04 & \underline{35.33} & \textbf{36.06} & 34.17 \\
Ref-Adv-s & 41.33 & 40.63 & \textbf{44.57} & \underline{43.17} & 36.87 & \textbf{38.09} & \underline{38.00} & 37.22 \\
\addlinespace[2pt]
ScreenSpot-Pro & 29.41 & 32.32 & \underline{34.09} & \textbf{34.85} & 16.70 & 20.30 & \underline{22.20} & \textbf{22.64} \\
UI-Vision & 17.78 & \underline{18.82} & 18.54 & \textbf{20.02} & 10.37 & 11.99 & \textbf{13.82} & \underline{13.47} \\
OSWorld-G & 39.61 & 39.02 & \underline{40.20} & \textbf{40.39} & 20.78 & 26.86 & \textbf{30.20} & \underline{29.22} \\
\midrule
Video-MMMU & 54.78 & \textbf{56.00} & 55.11 & \underline{55.33} & \underline{52.11} & \textbf{53.00} & 51.56 & 51.44 \\
MMVU (val) & \textbf{60.00} & \underline{59.10} & 57.90 & 58.30 & \textbf{59.00} & 57.50 & \underline{58.50} & 57.40 \\
Video SimpleQA & \textbf{38.69} & \underline{38.49} & 37.63 & 38.23 & 37.02 & \textbf{38.29} & \underline{37.22} & 36.82 \\
MME-VideoOCR & 59.95 & \textbf{60.60} & \underline{60.40} & 60.25 & 54.55 & \textbf{57.15} & \underline{56.70} & 55.35 \\
LVBench & \underline{47.90} & \textbf{48.29} & 47.26 & 47.06 & 44.22 & \textbf{45.90} & \underline{44.61} & 44.16 \\
MLVU (MCQ) & 70.47 & \textbf{70.98} & \underline{70.61} & 69.64 & 68.40 & \textbf{69.18} & \underline{68.91} & 67.43 \\
Video-MME-v2 (Avg Acc) & \textbf{30.09} & 28.58 & 29.53 & \underline{29.66} & \underline{28.27} & 27.84 & \textbf{28.64} & 28.17 \\
MVBench & 61.54 & \textbf{62.72} & \underline{62.04} & 61.29 & 59.84 & \textbf{61.07} & \underline{60.29} & 60.07 \\
TVBench & 55.17 & \textbf{55.56} & \underline{55.49} & 54.53 & \underline{52.55} & \textbf{53.11} & 51.33 & 52.12 \\
TOMATO & \textbf{28.57} & \underline{28.10} & 27.29 & 28.03 & \textbf{27.36} & 26.82 & 26.28 & \underline{27.29} \\
\midrule
All (30) & 44.40 & 44.73 & \textbf{45.17} & \underline{45.08} & 39.37 & 40.50 & \textbf{41.16} & \underline{40.56} \\
\bottomrule
\end{tabular*}
\end{table*}

\clearpage

\end{document}